\documentclass[10pt,twocolumn,letterpaper]{article}

\usepackage[pagenumbers]{wacv}
\usepackage[accsupp]{axessibility}  %

\usepackage[utf8]{inputenc}
\usepackage[T1]{fontenc}
\usepackage{xspace}

\usepackage{url}
\usepackage{booktabs}
\usepackage{amsfonts}
\usepackage{nicefrac}
\usepackage{microtype}
\usepackage{xcolor}
\usepackage{graphicx}
\usepackage{wrapfig}
\usepackage{multirow}
\usepackage{makecell}
\usepackage{diagbox}

\usepackage{textgreek}

\usepackage{amsmath}
\usepackage{amssymb}
\usepackage{mathtools}
\usepackage{amsthm}
\usepackage{bm}

\usepackage{array}
\usepackage{tabularx}
\usepackage{colortbl}

\usepackage{float}
\usepackage{subcaption}

\usepackage{algorithm}
\usepackage{algorithmic}

\definecolor{basecolor}{HTML}{4472C4}    %
\definecolor{changecolor}{HTML}{C55A11}  %
\definecolor{matchgreen}{RGB}{34, 139, 34}   %

\usepackage{booktabs}
\usepackage{pifont}
\usepackage{graphicx}

\providecommand{\cmark}{\ding{51}}

\usepackage{siunitx}

\usepackage{xltabular}
\usepackage{booktabs}
\usepackage{array}
\usepackage{seqsplit}
\usepackage{caption}
\newcolumntype{L}[1]{>{\raggedright\arraybackslash}p{#1}}

\usepackage{enumitem}

\usepackage{caption}

\definecolor{wacvblue}{rgb}{0.21,0.49,0.74}
\usepackage[pagebackref,breaklinks,colorlinks,allcolors=wacvblue]{hyperref}

\def\wacvPaperID{936} %
\def\confName{WACV}
\def\confYear{2027}

\title{\bench: Benchmarking Camera-Geometry Robustness in Multi-Camera BEV Perception}

\newcommand{\bench}{RoboGeo\xspace}

\author{%
Jeongtae Kim\textsuperscript{1,*},
Giyong Moon\textsuperscript{2,*},
Chanyoung Lee\textsuperscript{3},
Soonmin Hwang\textsuperscript{2,\dag} \\[0.2em]
{\small Dept. of Future Mobility\textsuperscript{1}, Dept. of Automotive Engineering\textsuperscript{2},} \\
{\small Dept. of Automotive Engineering (Automotive-Computer Convergence)\textsuperscript{3}, Hanyang University, Seoul, South Korea} \\[0.1em]
{\small\texttt{\{jt0227, shdragron, lcy1221, soonminh\}@hanyang.ac.kr}} \\[0.3em]
}

\begin{document}
\maketitle
{\renewcommand{\thefootnote}{}%
\footnotetext{\textsuperscript{*}Jeongtae and Giyong contributed equally to this work.}%
\footnotetext{\textsuperscript{\dag}Corresponding author.}%
\footnotetext{\copyright~2027 IEEE. Personal use of this material is permitted. Permission from IEEE must be obtained for all other uses, in any current or future media, including reprinting/republishing this material for advertising or promotional purposes, creating new collective works, for resale or redistribution to servers or lists, or reuse of any copyrighted component of this work in other works.}}
\begin{abstract}
Multi-camera bird's-eye-view (BEV) perception models are commonly trained and evaluated on a fixed camera rig. However, real deployment may involve camera-mounting changes on the same vehicle or transfer to different vehicle platforms. Existing evaluations rely on proxies rather than reproducing such camera-geometry changes. Extrinsic-only perturbation leaves the input images unchanged, whereas cross-domain generalization entangles camera geometry with domain shift. We introduce \textbf{RoboGeo}, a CARLA-based benchmark for camera-geometry robustness in multi-camera BEV perception. RoboGeo re-renders the same scenes under changed camera geometry, producing geometrically consistent image--extrinsic pairs. We define three diagnostic conditions that separate extrinsic-only perturbation, viewpoint change with base extrinsics, and viewpoint change with the corresponding extrinsics. RoboGeo provides two protocols, viewpoint perturbation and cross-platform transfer to the SUV and Bus layouts. Robustness under each is quantified by the mean Viewpoint Robustness Score (mVRS) and the Cross-Platform Transfer Score (CTS), respectively. We benchmark representative BEV segmentation and 3D object detection models, providing insights into the relationship between view transformation and camera-geometry robustness.
Project page: \url{https://robogeo2027.github.io}
\end{abstract}    
\vspace{-0.15in}
\section{Introduction}

\label{sec:intro}
\begin{figure}[t]
\centering
\includegraphics[width=0.48\textwidth]{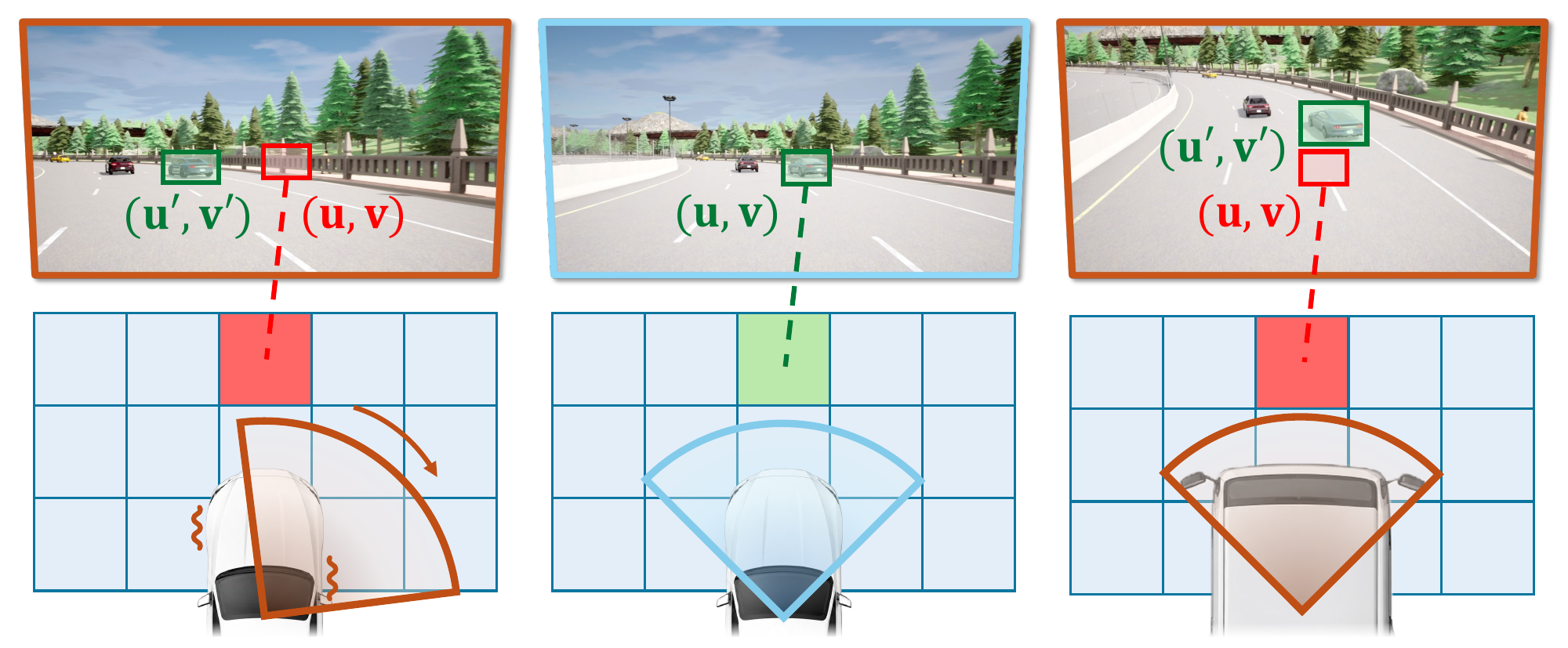}
\caption{\textbf{Camera-geometry change breaks the BEV--image correspondence.}
Under the original rig (middle), a BEV cell maps to pixel $(u,v)$. When the rig changes on
the same vehicle (\textit{viewpoint perturbation}, left) or the layout changes across
vehicles (\textit{cross-platform transfer}, right), the cell's content moves to $(u',v')$,
but the model still reads from $(u,v)$, degrading the prediction.
\textcolor{matchgreen}{Green} indicates the correct correspondence, and \textcolor{red}{red} indicates the misaligned correspondence.}
\label{fig:teaser}
\end{figure}
Multi-camera bird's-eye-view (BEV) perception has become a widely used paradigm for
camera-based autonomous driving, supporting BEV
segmentation~\cite{lss,gaussianlss,cvt,pointbev,bevsegformer,lara,dspe}, 3D object
detection~\cite{detr3d,bevdet,bevdepth,bevformer,dfa3d,cape}, and end-to-end driving~\cite{vad,uniad}.
Because these models inform safety-critical driving decisions, they must stay reliable
under the conditions met at deployment~\cite{saftyperception}. Robustness
benchmarks~\cite{robobev, dong2023benchmark,semanrobo, zhu2023understanding} have so far concentrated on image-level
corruptions such as adverse weather, motion blur, and sensor noise, which perturb
image appearance. By contrast, robustness to changes in camera geometry remains relatively underexplored.

\begin{figure*}[h!]
  \centering
  \includegraphics[width=1.0\textwidth]{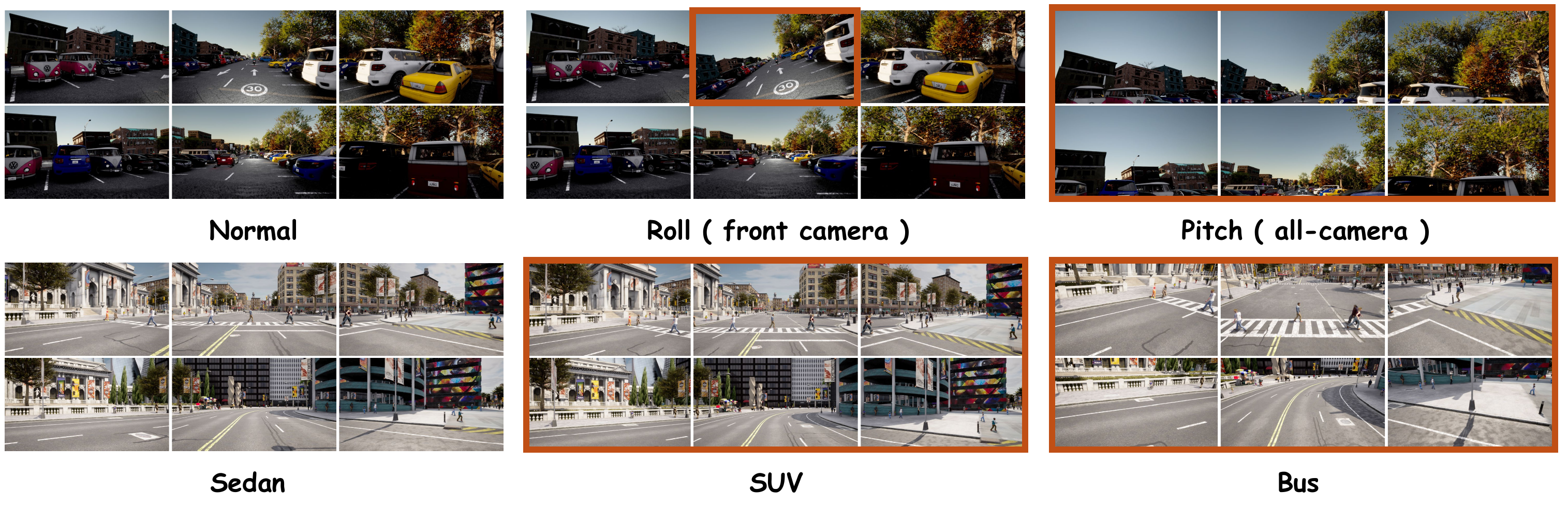}
\caption{\textbf{Example images from \bench.} Six-camera images re-rendered from
the same scene under changed camera geometries, outlined in
\textcolor{changecolor}{brown}. Top: viewpoint perturbation, with a per-camera
roll of the front camera and an all-camera pitch. Bottom: cross-platform
transfer, with the same scene rendered from the SUV and Bus layouts.}
    \label{fig:data}
\end{figure*}

Camera-geometry changes arise in two deployment settings. First, a camera-rig change occurs on a single vehicle. Localized causes such as vibration, thermal deformation, or mount loosening shift individual cameras~\cite{vibration, onlinephysic, onlinecal_ral}. Whole-vehicle motion such as acceleration, braking, or tire blow-out instead shifts all cameras together~\cite{onlinerotatioonal, garkt}. In each case the perception system continues to use the unchanged extrinsics, creating an image--extrinsic mismatch.
Second, a \emph{camera-layout change} occurs across platforms, where a model trained
on one vehicle is deployed on another whose cameras are mounted at different heights
and orientations. Because re-collecting data and training for each new platform is
costly, a model should ideally transfer to a new layout without retraining. In both
cases, the model must handle viewpoints and camera layouts unseen during training. Since BEV models rely on camera geometry, explicitly or implicitly, to map 2D observations into BEV space, these changes misalign the resulting BEV features and degrade predictions as illustrated in \cref{fig:teaser}.

Existing evaluations rely on a proxy rather than reproducing the actual camera-geometry change. Most robustness
studies apply \emph{extrinsic-only perturbation}, modifying the extrinsic
matrices while holding the input images fixed~\cite{petrv2,cape,bevformer, bevheight,dspe,garkt}. In
reality, however, camera motion also alters the image itself, a \emph{viewpoint
change} that extrinsic-only perturbation does not capture, and therefore does not reflect a realistic camera-geometry change. Cross-domain generalization~\cite{eaformer,coin3d,pdbev} changes camera layouts but also changes scene content and data distributions. The camera-geometry effect is therefore entangled
with domain shift, making it difficult to attribute performance degradation to camera geometry. Recent studies have explored robustness to
viewpoint and camera-configuration changes within the same domain~\cite{nvidia_viewpoint,unidrive,charm3r,vrdrive}.
However, existing evaluations do not provide a unified benchmark that covers both
camera-rig changes and cross-platform camera-layout changes while systematically
comparing matched and mismatched image--extrinsic pairs.

We introduce \bench, a benchmark for camera-geometry robustness in
multi-camera BEV perception. For each camera-geometry change, \bench{} re-renders
the same scenes under the changed six-camera geometry and records the
corresponding extrinsics, producing geometrically consistent image--extrinsic pairs (\cref{fig:data}). 
\bench{} provides two complementary protocols. First, the \emph{viewpoint perturbation}
protocol is designed to model camera-rig changes by applying per-camera and all-camera roll, pitch, and
yaw rotations within the same vehicle platform. Second, the \emph{cross-platform
transfer} protocol deploys Sedan-trained models on the SUV and Bus camera layouts without
retraining. For each geometry change,
\bench{} defines one normal condition and three diagnostic conditions that separate extrinsic-only perturbation (\textsc{Ext}), viewpoint change with base
extrinsics (\textsc{Img}), and viewpoint change with the corresponding changed extrinsics (\textsc{Cal}). We quantify
robustness under the two protocols with the mean Viewpoint Robustness Score
(mVRS) and the Cross-Platform Transfer Score (CTS), respectively. Using this diagnostic setup, we evaluate representative BEV segmentation and 3D object detection models and report four findings. First, extrinsic-only perturbation is not a reliable proxy for viewpoint robustness, underestimating the true degradation. Second, correct extrinsics recover yaw across methods but pitch and roll only for backward projection. Third, depth-supervised forward projection collapses under the cross-platform layout shift. Fourth, recalibrating to the target extrinsics mainly benefits backward projection.

Our contributions are summarized as follows:

\begin{itemize}[leftmargin=1em]

\item We introduce \bench{}, to our knowledge the first benchmark to cover both camera-rig and cross-platform changes for camera-geometry robustness in multi-camera BEV perception, spanning 212 camera geometries.

\item We define one normal and three diagnostic image--extrinsic conditions that separate a real viewpoint change from an extrinsic-only perturbation and isolate the recovery from recalibration, and propose two protocol-level metrics, mVRS and CTS.

\item Evaluating six 3D detection and seven BEV segmentation models, we find that extrinsic-only perturbation underestimates the degradation from viewpoint change, and that both recalibration recovery and cross-platform transfer depend on the view-transformation method.
\end{itemize}

\section{Related Work}
\label{sec:related_work}

\subsection{Viewpoint Robustness in BEV Perception}

Prior work has evaluated viewpoint robustness in BEV perception by perturbing the camera
extrinsic matrices at inference while holding the input images fixed, an
extrinsic-only perturbation~\cite{petrv2,bevformer,bevheight,dspe,cape,garkt}. In particular,
DSPE~\cite{dspe} and CAPE~\cite{cape} report improved robustness under this setting.
However, real tilt or mounting errors change the captured image, so evaluations that
perturb only the extrinsics reproduce the effect only indirectly. Recent work~\cite{nvidia_viewpoint,vrdrive} instead releases data with
changed viewpoints. Klinghoffer et al.~\cite{nvidia_viewpoint} provide a single-camera CARLA dataset of
viewpoint changes for BEV segmentation, and VR-Drive~\cite{vrdrive} renders
viewpoint-changed nuScenes data with 3D Gaussian Splatting for end-to-end driving.
Both supply viewpoint-changed images, but each is limited, one to a single camera and the other to novel-view synthesis of real scenes. Novel-view synthesis reconstructs a scene from existing images, which introduces
artifacts and loses fine detail. CamShift~\cite{camshift} shows that detectors perform
worse on such synthesized images than on images rendered directly by a simulator.
\bench{} instead renders every viewpoint and platform directly in the simulator across
all six cameras, avoiding these artifacts.

\subsection{Cross-Configuration Generalization}
Deploying BEV perception models across vehicles requires generalization to camera
placements that differ in mounting height, spacing, and orientation. Cross-domain
generalization~\cite{beval, coin3d, pdbev, dgbev, eaformer} evaluates this across real
datasets, but transferring between datasets entangles camera geometry with scene content,
sensor characteristics, and data distributions. Other work therefore studies
cross-configuration changes within the same domain. UniDrive~\cite{unidrive} considers
changes in camera count and intrinsics, and CHARM3R~\cite{charm3r} focuses on unseen
camera heights for monocular 3D detection. CamShift~\cite{camshift} builds a CARLA benchmark for the cross-sensor gap between Sedan
and SUV camera setups and evaluates 3D detectors on it. \bench{} extends this evaluation
to viewpoint perturbation on the same vehicle, a third platform, the Bus, and BEV
segmentation (\cref{tab:dataset_comparison}). It also provides diagnostic conditions that separate the effect of viewpoint
change from that of calibration.

\begin{figure*}[t]
  \centering
  \includegraphics[width=1.0\textwidth]{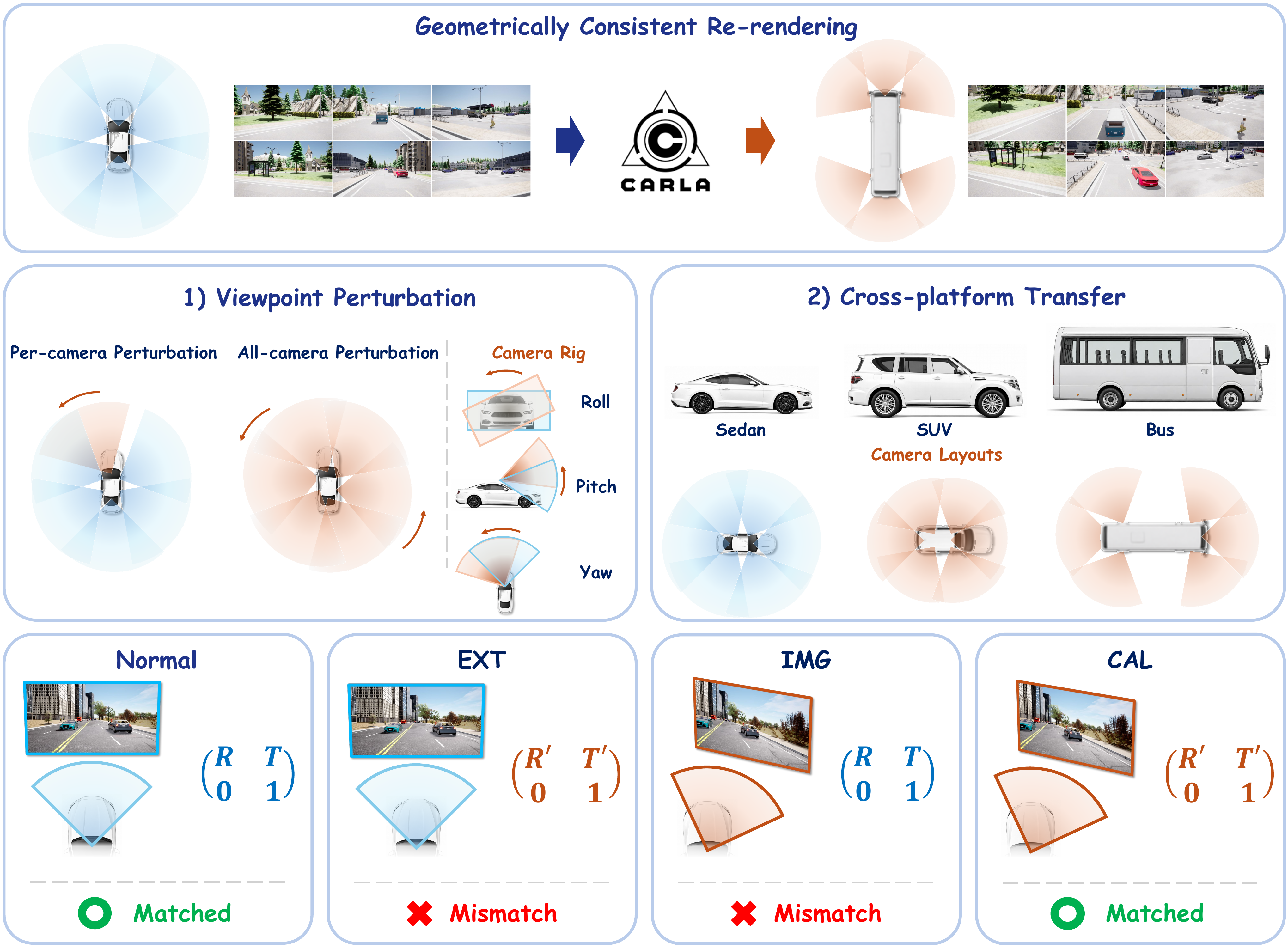}
\caption{\textbf{\bench{} benchmark design.}
  Throughout, \textcolor{basecolor}{blue} indicates the base camera geometry and
  \textcolor{changecolor}{brown} the changed geometry. (Top) Given the base rig,
  CARLA re-renders the same scene under each changed camera geometry, producing
  geometrically consistent image--extrinsic pairs. (Middle) Two geometry-change
  protocols. \emph{Viewpoint perturbation} rotates a single camera or all six
  cameras of the base rig about the roll, pitch, or yaw axis, and
  \emph{cross-platform transfer} deploys the Sedan-trained model on the SUV and Bus
  layouts. (Bottom) One normal and three diagnostic conditions.
  \textsc{Normal} and \textsc{Cal} use matched image--extrinsic pairs, whereas
  \textsc{Ext} and \textsc{Img} intentionally mismatch them.}
    \label{fig:main}
\end{figure*}

\section{\bench}
\label{sec:benchmark}

\subsection{Benchmark Design}
\label{sec:design}

With \bench{}, we evaluate the camera-geometry robustness of multi-camera BEV
perception models. Throughout the paper, we refer to the cameras mounted on a vehicle as its camera
\emph{rig}, to their platform-specific placement as its camera \emph{layout}, and to the
canonical Sedan configuration as the \emph{base} configuration. A camera-rig change keeps the same platform and rotates one or more cameras about their
camera centers, so only camera orientation varies. A camera-layout change instead moves to a
different platform and remounts all six cameras, changing height, spacing, and
orientation together. For both BEV vehicle segmentation and 3D object
detection, each model is trained only on the base configuration and evaluated
on unseen camera geometries without retraining. \bench{} provides two
protocols, \emph{viewpoint perturbation} and \emph{cross-platform transfer}
(\cref{sec:platform}), under the image--extrinsic conditions of
\cref{sec:eval-conditions}.

\begin{table}[t]
\centering
\scriptsize
\setlength{\tabcolsep}{4pt}
\renewcommand{\arraystretch}{1.15}
\begin{tabular}{l c c c c >{\centering\arraybackslash}p{0.9em} >{\centering\arraybackslash}p{0.9em} >{\centering\arraybackslash}p{0.9em} c}
\toprule
& & & & & \multicolumn{3}{c}{Rotation} & \\
\cmidrule(lr){6-8}
Dataset & Synth. & \#\,Cam & \#\,Geo & Layout & R & P & Y & Intr. \\
\midrule
Klinghoffer~\cite{nvidia_viewpoint} & C\,+\,NVS & 1    & 42      & \cmark &        & \cmark & \cmark &        \\
VR-Drive~\cite{vrdrive}             & NVS       & 6    & 5       & \cmark &        & \cmark &        &        \\
UniDrive~\cite{unidrive}            & C         & 4--8 & 8       & \cmark &        &        &        & \cmark \\
CamShift~\cite{camshift}            & C         & 6    & 2       & \cmark &        &        &        &        \\
CHARM3R~\cite{charm3r}              & C         & 1    & 11      & \cmark &        &        &        &        \\
\midrule
\rowcolor{black!7}\textbf{\bench{} (Ours)} & C & 6 & \textbf{212} &
  \cmark & \cmark & \cmark & \cmark & \\
\bottomrule
\end{tabular}
\caption{\textbf{\bench{} versus existing camera-geometry datasets.}
\#\,Cam is the camera count (a range means it is varied) and \#\,Geo the number of
distinct camera geometries each dataset evaluates. The Rotation (R: roll, P: pitch, Y:
yaw), Layout (camera height and platform), and Intrinsics columns mark which factors
each dataset varies. Synth.\ is the data synthesis method, either CARLA (C) or novel-view
synthesis (NVS).}
\label{tab:dataset_comparison}
\end{table}

\subsection{Data}
\label{sec:data}
\bench{} is built on SimBEV~\cite{simbev}, a data generation tool based on
CARLA~\cite{carla}. We construct the benchmark by systematically varying camera geometry
over a shared set of driving scenes. For each geometry, CARLA geometrically re-renders
the six multi-view images with their corresponding extrinsics. Intrinsics are held fixed
throughout, leaving the camera pose as the only quantity that varies. We convert the annotations into the nuScenes~\cite{nuscenes} schema. On top of this, we generate object attributes and a four-level visibility label following nuScenes~\cite{nuscenes}, which measures how much of each object is visible across the cameras, computed per platform from depth and the 3D bounding boxes. Because occlusion depends on the camera mounting geometry~\cite{bevheight}, this visibility varies across platforms (see the supplementary). 

\bench{} comprises 268 driving scenes, split into 220 for training and 48 held out for
evaluation. We render the full training and evaluation splits at 5\,Hz for all three
platforms (Sedan, SUV, and Bus), giving 17{,}380 training frames and 3{,}792 evaluation
frames per platform. For viewpoint perturbation, we render the 210 geometries produced by
the per-camera and all-camera rotations. Together with the SUV and Bus layouts, \bench{}
spans 212 distinct camera geometries beyond the base configuration.

\subsection{Geometry-Change Protocols}
\label{sec:protocols}

\paragraph{Viewpoint perturbation.}
\label{sec:viewpoint}
This protocol models camera-rig changes by rigidly rotating cameras of the base rig in roll, pitch, or yaw about their camera centers.
We adopt the per-axis rotation range of \cite{nvidia_viewpoint} and
extend it from a single camera to the full six-camera rig. Each axis is perturbed at
$\theta \in \{\pm4^\circ, \pm8^\circ, \pm12^\circ, \pm16^\circ, \pm20^\circ\}$, yielding
30 single-axis perturbations in total. We apply these rotations under two modes,
per-camera and all-camera.
The \textbf{per-camera} mode perturbs one of the six cameras, front-left (\textsc{FL}),
front (\textsc{F}), front-right (\textsc{FR}), back-left (\textsc{BL}), back
(\textsc{B}), or back-right (\textsc{BR}), while the other five stay unchanged. This
mode models changes localized to a single camera, and we repeat the procedure for each
of the six cameras. The \textbf{all-camera} mode applies the same rotation to all six
cameras simultaneously, producing a coordinated viewpoint change in which no
camera retains its \emph{base} orientation.

\vspace{-0.2in}

\paragraph{Cross-platform transfer.}
\label{sec:platform}
This protocol replaces the base layout with platform-specific camera layouts for the
\textbf{SUV} and \textbf{Bus} (\cref{fig:main}), remounting all six cameras. The detailed camera configuration and a visualization of each layout are provided in the supplementary.

\subsection{Evaluation Conditions}
\label{sec:eval-conditions}

The bottom row of \cref{fig:main} illustrates one normal and three diagnostic
image--extrinsic conditions. The \emph{changed} camera geometry is a per-camera or all-camera rotation of the base rig
under viewpoint perturbation, and the SUV or Bus layout under cross-platform transfer.

These conditions pair images and extrinsics as follows. \textsc{Normal} uses base
images with base extrinsics, the same configuration the models are trained on.
\textsc{Ext} uses base images with changed extrinsics, reproducing the extrinsic-only
perturbation evaluated in prior work~\cite{petrv2,bevformer,bevheight,dspe,cape,garkt}. \textsc{Img} uses changed
images with base extrinsics. \textsc{Cal} uses changed images with their corresponding
extrinsics. We analyze these conditions through two gaps. The \textsc{Ext}--\textsc{Img} gap contrasts
extrinsic-only perturbation with actual viewpoint change, and the \textsc{Img}--\textsc{Cal} gap measures
the effect of supplying the correct extrinsics for the viewpoint change.

The primary condition follows from the situation each protocol models. In viewpoint
perturbation, the change may go undetected, and the system keeps using the base
extrinsics. \textsc{Img} is therefore the deployed condition, while \textsc{Cal} shows how
much perfect recalibration would recover. In cross-platform transfer, the change is intentional, and the target vehicle can be calibrated before deployment. \textsc{Cal} then
measures transfer with the target extrinsics, while \textsc{Img} probes the stricter
calibration-free setting. \textsc{Ext} does not correspond to any real deployment scenario. We
retain \textsc{Ext} only under viewpoint perturbation, as a comparison with prior extrinsic-only perturbation evaluations.

\subsection{Performance Metrics}
\label{sec:pm}
We evaluate task performance with each task's standard metric. For BEV segmentation, we
report Intersection-over-Union (IoU) between the predicted BEV vehicle mask $\hat{M}$,
thresholded at $0.5$, and the ground-truth mask $M$:
\begin{equation}
  \mathrm{IoU} = \frac{|\hat{M}\cap M|}{|\hat{M}\cup M|}.
\end{equation}
For 3D object detection, we adapt the nuScenes Detection Score (NDS)~\cite{nuscenes} to
the CARLA domain as the CARLA Detection Score (CDS). Following NDS, we use five
true-positive error types, translation, scale, orientation, velocity, and attribute,
abbreviated ATE, ASE, AOE, AVE, and AAE. For each error type $\mathrm{TP}$, we average
its per-class value $\mathrm{TP}_c$ over the six SimBEV~\cite{simbev} classes
$\mathbb{C}$ to obtain the mean error:
\begin{equation}
  \mathrm{mTP} = \frac{1}{|\mathbb{C}|}\sum_{c\in\mathbb{C}} \mathrm{TP}_c .
\end{equation}
We collect the five mean errors into
$\mathbb{TP}=\{\mathrm{mATE},\mathrm{mASE},\mathrm{mAOE},\mathrm{mAVE},\mathrm{mAAE}\}$
and combine them with mean average precision (mAP) into the CDS:
\begin{equation}
  \mathrm{CDS} = \frac{1}{10}\left[\, 5\,\mathrm{mAP}
  + \sum_{\mathrm{mTP}\in\mathbb{TP}} \bigl(1-\min(1,\mathrm{mTP})\bigr) \right].
\end{equation}
We denote the task performance by $P$ (IoU or CDS), and $P_{\textsc{Normal}}$ is the model's performance under the \textsc{Normal} condition.

\subsection{Robustness Metrics}
\label{sec:rm}
We propose two protocol-level robustness metrics, the mean Viewpoint Robustness Score
(mVRS) for viewpoint perturbation and the Cross-Platform Transfer Score (CTS) for
cross-platform transfer.

\vspace{-0.10in}

\paragraph{Mean Viewpoint Robustness Score (mVRS).}
We evaluate viewpoint robustness over the perturbation grid
\begin{equation}
\mathcal{G} = \{\mathrm{roll},\mathrm{pitch},\mathrm{yaw}\}
\times \{\pm4^\circ,\pm8^\circ,\pm12^\circ,\pm16^\circ,\pm20^\circ\},
\label{eq:perturbation_grid}
\end{equation}
where each $(a,\theta)\in\mathcal{G}$ pairs a rotation axis $a$ with a signed
perturbation angle $\theta$. 
Let $\mathcal{V} = \{\mathrm{FL},\mathrm{F},\mathrm{FR},\mathrm{BL},
\mathrm{B},\mathrm{BR}\}$ denote the six cameras and
$\mathcal{M} = \mathcal{V}\cup\{\mathrm{all}\}$, where $m\in\mathcal{V}$ perturbs
only camera $m$ (per-camera mode) and $m=\mathrm{all}$ perturbs all six cameras
simultaneously (all-camera mode). For an evaluation condition
$c\in\{\textsc{Ext},\textsc{Img},\textsc{Cal}\}$, let $P_c^{(m,a,\theta)}$ denote
the task performance for $m\in\mathcal{M}$ and perturbation
$(a,\theta)\in\mathcal{G}$. The Viewpoint Robustness Score (VRS) for each
$m\in\mathcal{M}$ is
\begin{equation}
  \mathrm{VRS}_c^{(m)} = \frac{1}{|\mathcal{G}|}
  \sum_{(a,\theta)\in\mathcal{G}}
  \frac{P_c^{(m,a,\theta)}}{P_{\textsc{Normal}}}.
\end{equation}
The mean Viewpoint Robustness Score (mVRS) averages over $\mathcal{M}$:
\begin{equation}
  \mathrm{mVRS}_c = \frac{1}{|\mathcal{M}|}
  \sum_{m\in\mathcal{M}} \mathrm{VRS}_c^{(m)}.
\end{equation}

\paragraph{Cross-Platform Transfer Score (CTS).}
For target platform $r\in\mathcal{R}=\{\text{SUV},\text{Bus}\}$ and condition
$c\in\{\textsc{Img},\textsc{Cal}\}$, let $P_c^{(r)}$ denote the performance of the
Sedan-trained model evaluated on platform $r$ without retraining. We define the
Cross-Platform Transfer Score (CTS) as
\begin{equation}
  \mathrm{CTS}_c^{(r)} =
  \frac{P_c^{(r)}}{P_{\mathrm{oracle}}^{(r)}},
\end{equation}
where the oracle $P_{\mathrm{oracle}}^{(r)}$ is the performance of a model trained and
evaluated directly on platform $r$. Each platform layout covers a different field of
view and captures a different number of objects per view, so the best achievable
performance differs across platforms. Normalizing by the
oracle removes this platform-specific difficulty, leaving CTS to measure only the
performance lost by transferring a Sedan-trained model.

\providecommand{\rc}[2]{%
  \makecell{#1\\[-1.5pt]{\scriptsize(#2)}}%
}

\providecommand{\paradigmrule}{%
  \arrayrulecolor{black!20}%
  \cmidrule(lr){1-12}%
  \arrayrulecolor{black}%
}

\newcommand{\vtwo}[1]{\multirow{2}{*}[-1\baselineskip]{#1}}
\newcommand{\vthree}[1]{\multirow{3}{*}[-2\baselineskip]{#1}}
\newcommand{\vone}[1]{\makecell{#1}}

\colorlet{primshade}{black!7}
\colorlet{extgray}{black!45}

\begin{table*}[h]
\centering

\setlength{\cmidrulewidth}{0.3pt}

\small
\setlength{\tabcolsep}{4.5pt}
\renewcommand{\arraystretch}{1.05}

\begin{tabular}{cl
  c >{\color{extgray}}c >{\columncolor{primshade}}c c
  | c c >{\columncolor{primshade}}c
  c c >{\columncolor{primshade}}c}
\toprule
\multirow{3}{*}{View Transformation} & \multirow{3}{*}{Model}
  & \multicolumn{4}{c}{Viewpoint Perturbation~--~mVRS (\%)}
  & \multicolumn{6}{|c}{Cross-Platform~--~CTS (\%)} \\

\cmidrule(lr){3-6}
\cmidrule(lr){7-12}

  & & \multicolumn{4}{c}{Sedan}
  & \multicolumn{3}{|c}{SUV}
  & \multicolumn{3}{c}{Bus} \\

\cmidrule(lr){3-6}
\cmidrule(lr){7-9}
\cmidrule(lr){10-12}

  & & $P_{\textsc{Normal}}$ & \textsc{Ext} & \textbf{\textsc{Img}} & \textsc{Cal}
  & $P^{(\text{SUV})}_{\mathrm{oracle}}$ & \textsc{Img} & \textbf{\textsc{Cal}}
  & $P^{(\text{Bus})}_{\mathrm{oracle}}$ & \textsc{Img} & \textbf{\textsc{Cal}} \\

\midrule
\multicolumn{12}{l}{\textbf{Task 1: 3D Object Detection}} \\
\midrule

\vtwo{Forward-projection}
  & BEVDet$^\dagger$~\cite{bevdet}
  & 0.517 & 89.1 & 83.0 & 87.5
  & 0.535 & 17.0 & 16.1
  & 0.373 & 0.2 & 22.8 \\

  & BEVDepth$^\dagger$~\cite{bevdepth}
  & \underline{0.535} & 90.2 & 82.8 & 87.4
  & 0.547 & 10.3 & 5.7
  & 0.418 & 0.1 & 16.6 \\

\paradigmrule

\vthree{Backward-projection}
  & BEVFormer~\cite{bevformer}
  & 0.504 & 83.2 & 83.9 & 93.6
  & 0.503 & 37.2 & \underline{71.9}
  & 0.547 & 18.0 & \underline{40.1} \\

  & DFA3D$^\dagger$~\cite{dfa3d}
  & 0.489 & 90.5 & \textbf{86.1} & 93.1
  & 0.514 & 38.8 & 47.5
  & 0.556 & 28.8 & \textbf{48.1} \\

  & DETR3D~\cite{detr3d}
  & 0.533 & 84.3 & \underline{84.1} & 96.0
  & 0.560 & 34.9 & \textbf{76.9}
  & 0.602 & 26.5 & 37.6 \\

\paradigmrule

\vone{Projection-free}
  & CAPE$^\ddagger$~\cite{cape}
  & \textbf{0.555} & 94.0 & 83.9 & 88.6
  & 0.596 & 33.8 & 34.3
  & 0.449 & 36.0 & 32.9 \\

  \midrule
\multicolumn{12}{l}{\textbf{Task 2: BEV Vehicle Segmentation}} \\
\midrule

\vtwo{Forward-projection}
  & LSS~\cite{lss}
  & 0.445 & 88.4 & 81.9 & 86.3
  & 0.497 & 24.3 & 23.9
  & 0.567 & 17.4 & 17.1 \\

  & GaussianLSS~\cite{gaussianlss}
  & \textbf{0.489} & 90.7 & \textbf{84.5} & 92.1
  & 0.511 & 36.3 & \underline{40.9}
  & 0.582 & 14.1 & \underline{36.6} \\

\paradigmrule

\vtwo{Backward-projection}
  & BEVFormer~\cite{bevformer}
  & 0.455 & 80.2 & 79.6 & 88.2
  & 0.473 & 18.2 & 23.0
  & 0.542 & 18.8 & \textbf{36.8} \\

  & PointBeV~\cite{pointbev}
  & \underline{0.485} & 79.7 & 79.4 & 92.6
  & 0.510 & 23.2 & \textbf{67.5}
  & 0.544 & 10.3 & 20.5 \\

\paradigmrule

\vthree{Projection-free}
  & CVT~\cite{cvt}
  & 0.420 & 91.2 & \underline{83.8} & 90.9
  & 0.433 & 46.5 & 27.1
  & 0.477 & 17.5 & 2.4 \\

  & LaRa~\cite{lara}
  & 0.454 & 91.1 & 82.5 & 90.0
  & 0.490 & 31.0 & 38.5
  & 0.535 & 27.7 & 21.5 \\

  & DSPE$^\ddagger$~\cite{dspe}
  & 0.436 & 97.7 & 80.7 & 82.0
  & 0.454 & 26.7 & 27.1
  & 0.533 & 14.5 & 15.6 \\

\bottomrule
\end{tabular}

\caption{
\textbf{Main results on \bench.}
The \textsc{Ext}/\textsc{Img}/\textsc{Cal} columns are normalized robustness scores in
percent (mVRS for viewpoint perturbation, CTS for cross-platform transfer), and higher
is better. $P_{\textsc{Normal}}$ is each model's unperturbed performance and
$P^{(r)}_{\mathrm{oracle}}$ the performance of a model trained and evaluated on platform
$r$ (IoU for segmentation, CDS for detection). Models are grouped by view-transformation
method (the \emph{View Transformation} column). Shaded columns mark the primary
condition of each protocol, \textsc{Img} for viewpoint perturbation and \textsc{Cal} for
cross-platform transfer (\cref{sec:eval-conditions}), while \textsc{Ext} (gray) is
reported for analysis only. The best and second-best per task in each primary column and in $P_{\textsc{Normal}}$ are
shown in \textbf{bold} and \underline{underlined}. $^\dagger$~marks models trained with
explicit depth supervision. $^\ddagger$~marks models explicitly
designed to be robust to extrinsic viewpoint changes, i.e., under the \textsc{Ext}
condition.
}

\label{tab:main}
\vspace{+2.5mm}
\end{table*}

\vspace{-0.07in}
\section{Experimental Setup}
\label{sec:experiments}

\paragraph{BEV perception models.}
The view transformation is the module where a multi-camera BEV perception model
uses camera geometry to convert multi-view image features into the BEV
representation~\cite{fbbev, bevsurveya}. Forward-projection
methods scatter image features into BEV along predicted depth, backward-projection
methods sample image features by projecting query-associated 3D reference points
onto the image plane, and projection-free methods learn the transformation
without explicit projection. We benchmark six 3D
object detectors and seven BEV segmentation models that span all three view-transformation methods. For \textbf{3D object detection} we evaluate
forward-projection BEVDet~\cite{bevdet} and BEVDepth~\cite{bevdepth},
backward-projection BEVFormer~\cite{bevformer}, DFA3D~\cite{dfa3d}, and DETR3D~\cite{detr3d}, and
projection-free CAPE~\cite{cape}. For \textbf{BEV segmentation} we
evaluate forward-projection LSS~\cite{lss} and GaussianLSS~\cite{gaussianlss},
backward-projection BEVFormer~\cite{bevformer} and PointBeV~\cite{pointbev}, and
projection-free CVT~\cite{cvt}, LaRa~\cite{lara}, and DSPE~\cite{dspe}.

\vspace{-0.20in}

\paragraph{Training setup.}
All models are trained only on the Sedan split under the \textsc{Normal} condition. To isolate architectural robustness, all models share the same data and
annotations, while keeping their original optimizers, schedules, and losses, with no
data augmentation. For both tasks, training and evaluation use only objects with
visibility level $\geq 2$ (\cref{sec:data}). Temporal models are run as single-frame variants, so
camera-geometry robustness is measured per frame. Following each task's standard convention, 3D object detection models detect all
dynamic classes, using ImageNet-pretrained ResNet-50 backbones at
their standard resolutions and a $\pm51.2$\,m range. BEV segmentation models take
six images at $224{\times}480$ resolution and predict binary vehicle occupancy on a
$200{\times}200$ BEV grid at $0.5$\,m per cell. Depth-supervised detectors additionally
use CARLA-rendered depth. Each platform's oracle is trained with the same recipe. We report variance across three training seeds for representative models in the supplementary.
\begin{figure*}[t]
\centering
\includegraphics[width=1.0\textwidth]{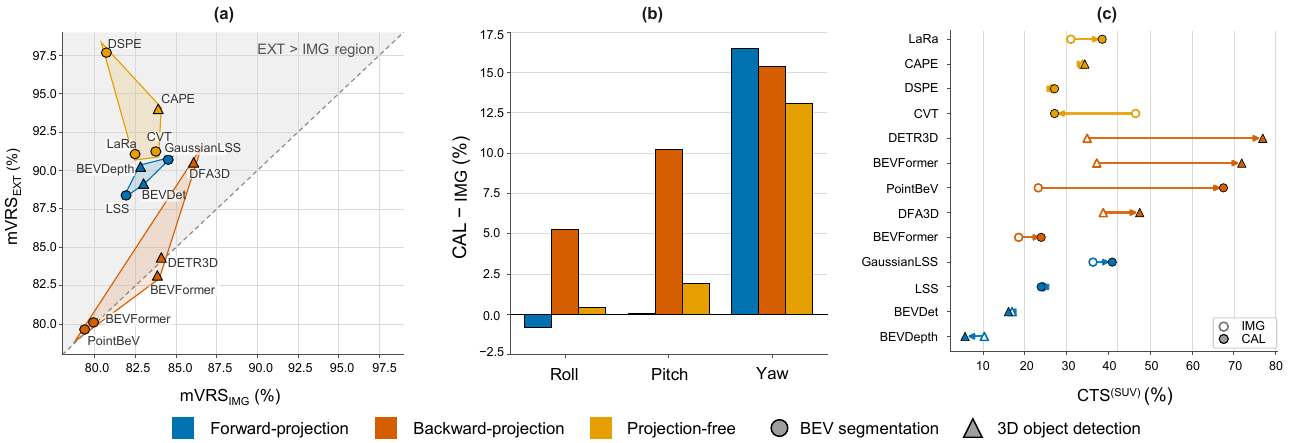}
\caption{\textbf{Diagnostic analysis of camera-geometry robustness.} Color denotes the
view-transformation method, while marker shape indicates the target task.
\textbf{(a)}~$\text{mVRS}_{\textsc{Ext}}$ ($y$-axis) vs. $\text{mVRS}_{\textsc{Img}}$
($x$-axis). The gray region above the diagonal marks where \textsc{Ext} underestimates the degradation relative to \textsc{Img}. \textbf{(b)}~Recalibration recovery
($\text{\textsc{Cal}}-\text{\textsc{Img}}$) broken down per rotation axis (roll, pitch,
yaw). \textbf{(c)}~SUV cross-platform transfer, where each arrow connects \textsc{Img}
(open marker) to \textsc{Cal} (filled marker) for the same model.}
\label{fig:analysis}
\vspace{+2.5mm}
\end{figure*}

\vspace{-0.07in}

\section{Analysis}
\label{sec:main-results}

\bench{} probes camera-geometry robustness through two complementary protocols,
viewpoint perturbation on a fixed platform (mVRS) and transfer to different camera
layouts (CTS). We analyze all thirteen entries by their
view-transformation method, examining viewpoint
perturbation (\cref{sec:VP}) and cross-platform transfer (\cref{sec:CP}) in turn.

\vspace{-0.03in}

\subsection{Viewpoint Perturbation}
\label{sec:VP}
Under \textsc{Img}, the primary condition for viewpoint perturbation, every model degrades
relative to its own \textsc{Normal}. For 3D object detection, BEVDepth~\cite{bevdepth} reaches an
mVRS of $82.8\%$ and DFA3D~\cite{dfa3d} the highest at $86.1\%$. For BEV segmentation,
PointBeV~\cite{pointbev} reaches $79.4\%$ and GaussianLSS~\cite{gaussianlss} the highest
at $84.5\%$. Even the most robust models in each task, DFA3D and GaussianLSS, lose more
than $13\%$ of their respective $P_{\textsc{Normal}}$.

\begin{figure}[h]
\centering
\includegraphics[width=\columnwidth]{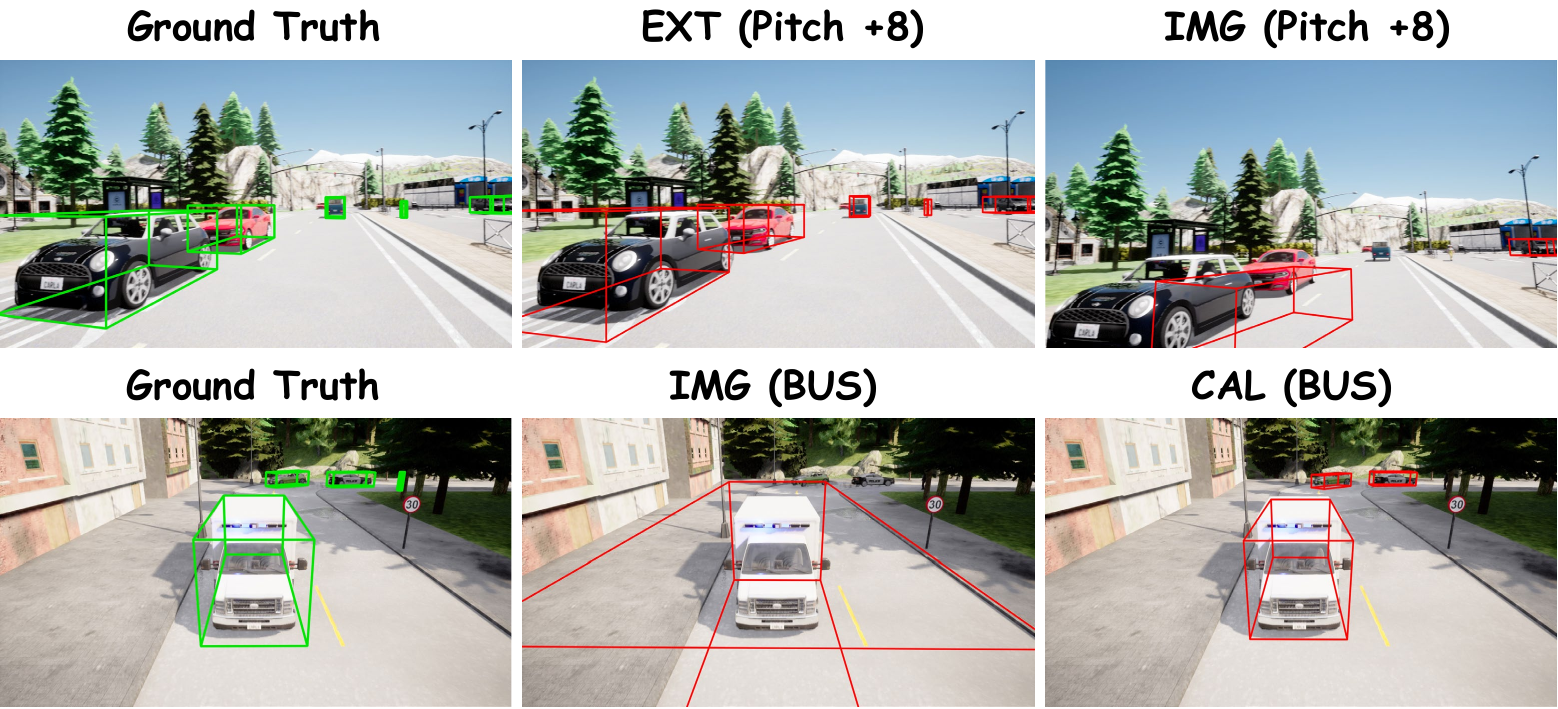}
\caption{
\textbf{Qualitative results under our diagnostic conditions.} Ground-truth boxes are
\textcolor{green!60!black}{green} and predictions \textcolor{red}{red}. (Top)
CAPE~\cite{cape} under a $+8^\circ$ pitch, where \textsc{Ext}
stays close to the ground truth while \textsc{Img} degrades, showing that extrinsic-only
perturbation underestimates the degradation from an actual viewpoint change. (Bottom) 
DFA3D~\cite{dfa3d} under cross-platform transfer to the Bus layout, where the degraded \textsc{Img} prediction recovers under \textsc{Cal}.
One camera is shown per panel, while predictions always use six-camera input.
}
\label{fig:qualitative}
\end{figure}

\vspace{-6pt}

\paragraph{Finding 1. Extrinsic robustness is not a reliable proxy for viewpoint robustness.}
As shown in
\cref{fig:analysis}(a), \textsc{Ext} reports higher mVRS than \textsc{Img} for most
models, indicating that \textsc{Ext} underestimates the degradation caused by viewpoint
change. The size of this gap follows the view-transformation method. Projection-free
models lie farthest above the diagonal, forward-projection models are in between, and
backward-projection models fall closest to it, where \textsc{Ext} and \textsc{Img}
nearly agree. Projection-free models are the most robust under \textsc{Ext} but lose this lead under \textsc{Img}, so this extrinsic robustness does not extend to actual viewpoint change. \Cref{fig:qualitative} (Top) illustrates this for CAPE under a pitch change, where the
\textsc{Ext} prediction stays accurate while \textsc{Img} degrades.

\vspace{-0.10in}

\paragraph{Finding 2. Correct extrinsics separate yaw from pitch and roll.}
The \textsc{Img} $\rightarrow$ \textsc{Cal} recovery depends on both the rotation axis and the view-transformation method (\cref{fig:analysis}(b)). Yaw perturbations are recovered across all three groups, indicating that yaw degradation is largely an image--extrinsic alignment error that corrected extrinsics can rectify. Pitch and roll, however, are more challenging as they alter the visible ground geometry, object scale, and vertical structure. Only backward-projection models recover them, resampling the image under the corrected geometry, whereas forward-projection and projection-free methods show little to no recovery.

\vspace{6pt}

\subsection{Cross-Platform Transfer}
\label{sec:CP}

The oracle, trained directly on each platform, varies across platforms. The Bus oracle exceeds the SUV oracle for segmentation but
falls below it for forward-projection detection.
Under \textsc{Cal}, the primary condition for cross-platform transfer,
backward-projection models transfer most robustly on both platforms. On the SUV, the milder of the two shifts, the best models recover much of the oracle, reaching $76.9\%$ for
detection and $67.5\%$ for segmentation. The Bus differs from the Sedan even more in
camera height, spacing, and orientation, where even the best models reach only
$48.1\%$ for detection and $36.8\%$ for segmentation, with most entries below half the oracle's performance. Since the target extrinsics are already supplied, the remaining gap cannot be
explained by calibration mismatch. Instead, the view transformation fails to generalize
across layout shifts, and the degradation grows with the size of the shift.

\vspace{-5pt}

\paragraph{Finding 3. Cross-platform transfer exposes brittle depth-supervised forward projection.}
Among forward-projection models, the collapse is limited to the depth-supervised BEVDet and BEVDepth, whereas LSS~\cite{lss} and GaussianLSS, which are trained without depth supervision, degrade but do not collapse. On the SUV, BEVDet and BEVDepth recover little even
with the target extrinsics, reaching only $16.1\%$ and $5.7\%$ under
$\mathrm{CTS}^{(\text{SUV})}_{\textsc{Cal}}$. On the Bus, under
$\mathrm{CTS}^{(\text{Bus})}_{\textsc{Img}}$, both collapse almost entirely, as
inaccurate depth under the changed layout corrupts the resulting BEV representation. The gap is not explained by depth supervision alone, since the depth-supervised backward-projection DFA3D transfers far better, reaching
$47.5\%$ under $\mathrm{CTS}^{(\text{SUV})}_{\textsc{Cal}}$. The failure therefore arises from the
combination of depth supervision and forward projection, where depth errors directly
corrupt the BEV representation, rather than from either factor alone.

\paragraph{Finding 4. Recalibrated target extrinsics mainly benefit backward projection.}
On the SUV, the \textsc{Img} $\rightarrow$ \textsc{Cal} comparison shows that the benefit of
target extrinsics depends strongly on the view-transformation method
(\cref{fig:analysis}(c)). Backward-projection models benefit the most, with every model improving. Their queries use
the extrinsics to project 3D reference points onto the 2D image, so supplying the target
extrinsics directly corrects the sampling. Forward-projection
and projection-free models benefit far less, with several failing to improve or even
degrading under \textsc{Cal}. On the Bus, backward-projection models again improve across the
board, with DFA3D recovering once the target extrinsics are supplied
(\cref{fig:qualitative}(Bottom)). The forward-projection BEVDet and BEVDepth recover here as well, since recalibration
corrects their severe \textsc{Img} misalignment, but they remain among the weakest in
transfer. The consistent gains from target extrinsics thus stay with backward projection.

\subsection{Existing Robustness Methods}
\label{sec:EM}
We further examine whether existing robustness methods close the gap exposed by \bench{}.
On top of the base models, we add cross-domain generalization methods (PD-BEV~\cite{pdbev}
for detection and EAFormer~\cite{eaformer} for segmentation) and a generic extrinsic
augmentation that perturbs only the training extrinsics. PD-BEV renders new viewpoints from BEV features during training to learn viewpoint-invariant features. EAFormer replaces CVT's~\cite{cvt}
learned positional encoding with an epipolar attention field that links each BEV cell to
its epipolar line in the camera views. Because extrinsic augmentation changes the
calibration but never the images, it adds little viewpoint robustness and even lowers
base performance, with $P_{\textsc{Normal}}$ dropping from $0.420$ to $0.388$ for CVT and
from $0.535$ to $0.518$ for BEVDepth. The two cross-domain methods help more than augmentation, with PD-BEV
raising the depth-supervised BEVDepth's Bus transfer from $16.6\%$ to $41.8\%$
$\mathrm{CTS}_{\textsc{Cal}}$ and EAFormer raising CVT's SUV transfer from $27.1\%$ to
$49.2\%$. However, none of these methods closes the gap on either protocol. Viewpoint robustness
improves but stays short of full invariance, and cross-platform transfer remains far
below the oracle. \bench{} therefore remains far from saturated.

\begin{table}[t]
\centering
\footnotesize
\setlength{\tabcolsep}{3pt}
\resizebox{\columnwidth}{!}{%
\begin{tabular}{l c
  >{\color{extgray}}c
  >{\columncolor{primshade}}c c
  >{\columncolor{primshade}}c >{\columncolor{primshade}}c}
\toprule
\multirow{2}{*}{Method} & \multirow{2}{*}{$P_{\textsc{Normal}}$}
 & \multicolumn{3}{c}{mVRS (\%)} & \multicolumn{2}{c}{$\mathrm{CTS}_{\textsc{Cal}}$ (\%)} \\
\cmidrule(lr){3-5}\cmidrule(lr){6-7}
 & & \textsc{Ext} & \textbf{\textsc{Img}} & \textsc{Cal} & SUV & Bus \\
\midrule
\multicolumn{7}{l}{\emph{BEV Segmentation}} \\
\midrule
CVT~\cite{cvt}            & 0.420 & 91.2 & 83.8 & 90.9 & 27.1 & 2.4 \\
\,+\,Extrinsic Aug.       & 0.388 & 100.0 & 87.1 & 87.2 & 42.5 & 8.9 \\
\,+\,EAFormer~\cite{eaformer} & 0.447 & 92.5 & 85.8 & 91.7 & 49.2 & 11.6 \\
\midrule
\multicolumn{7}{l}{\emph{3D Object Detection}} \\
\midrule
BEVDepth~\cite{bevdepth}  & 0.535 & 90.2 & 82.8 & 87.4 & 5.7 & 16.6 \\
\,+\,Extrinsic Aug.       & 0.518 & 91.0 & 83.9 & 88.1 & 10.8 & 20.3 \\
\,+\,PD-BEV~\cite{pdbev}  & 0.561 & 91.4 & 88.9 & 95.1 & 55.9 & 41.8 \\
\bottomrule
\end{tabular}}
\caption{\textbf{Existing methods do not close the gap on either protocol.}
EAFormer~\cite{eaformer}
and PD-BEV~\cite{pdbev} are cross-domain generalization methods built on CVT~\cite{cvt}
and BEVDepth~\cite{bevdepth}, and extrinsic augmentation perturbs the training
extrinsics.}
\label{tab:exist}
\end{table} 

\section{Conclusion}
\label{sec:conclusion}

We introduced \bench{}, a benchmark for camera-geometry robustness in multi-camera BEV perception. \bench{} re-renders the same driving scenes under changed camera geometry, giving geometrically consistent image--extrinsic pairs for evaluation. On these, it defines two complementary protocols, viewpoint perturbation and cross-platform transfer, scored by the mVRS and CTS metrics. Across thirteen representative detection and segmentation models, extrinsic-only perturbation underestimates the true degradation from an actual viewpoint change. Robustness also varies substantially with the view-transformation method. Existing robustness methods narrow but do not close the gap, which remains a substantial open challenge. We believe \bench{} can establish camera-geometry robustness as a standard axis for evaluating multi-camera BEV perception and drive the design of future models that remain reliable as camera rigs and platforms change.

\vspace{-3mm}

\paragraph{Limitations and future work.}
Constructing this study from real data is infeasible, since each driving scene occurs only once and cannot be re-recorded under different camera geometries, so evaluating all 212 distinct geometries on a shared set of scenes is only possible in simulation. This inevitably leaves an appearance gap to real-world sensors. \bench{} also holds intrinsics, camera count, and scene content fixed and currently spans three vehicle types, leaving the joint effect of these factors, broader platform sets, and validation on real sensors to future work.

\vspace{-5pt}

\section*{Acknowledgments}
This research was supported by the “Advanced GPU Utilization Support Program” funded by the Government of the Republic of Korea (Ministry of Science and ICT).

{
    \small
    \bibliographystyle{ieeenat_fullname}
    \bibliography{reference}
}

\end{document}